\ifdefined\BlindReview
  \documentclass[sigconf,review,anonymous]{acmart}
\else
  \documentclass[sigconf,nonacm]{acmart}
  \def\NamedReport{1}
\fi
\setcopyright{none}
\renewcommand\footnotetextcopyrightpermission[1]{}
\acmConference[]{}{}{}
\acmDOI{}
\acmISBN{}
\AtBeginDocument{%
  }
\usepackage{booktabs}
\usepackage{graphicx}
\usepackage{multirow}
\usepackage{tikz}
\usetikzlibrary{arrows.meta}
\definecolor{ink}{HTML}{213D5D}
\definecolor{sea}{HTML}{08685F}
\definecolor{plum}{HTML}{614480}
\definecolor{gold}{HTML}{925016}
\tikzset{unit/.style={rounded corners=2pt,thick,draw=ink!65,fill=ink!6,text=ink,align=center,font=\sffamily\footnotesize,minimum height=9mm,text width=21mm,inner sep=3pt},
 data/.style={unit,draw=sea!65,fill=sea!7,text=sea},
 ctrl/.style={unit,draw=plum!65,fill=plum!7,text=plum},
 edit/.style={unit,draw=gold!65,fill=gold!7,text=gold},
 flow/.style={-{Stealth[length=1.6mm]},semithick,draw=ink},
 tag/.style={font=\sffamily\scriptsize,text=ink,inner sep=2pt,fill=white}}
\newcommand{\api}[1]{\texttt{\detokenize{#1}}}
\newcommand{\phase}[1]{\par\noindent\textbf{#1.}\enspace}
\usepackage{array}
\newcolumntype{L}[1]{>{\raggedright\arraybackslash}p{#1}}
\begin{document}
\title{NetPilot: A Tool-Augmented LLM Agent for Gate-Level Netlist Analysis and Transformation}

\ifdefined\NamedReport
\newcommand{\ProjectByline}{Yonghao Wang\textsuperscript{*}, Zebang Zhou\textsuperscript{*}, Yutao Wang\textsuperscript{*}, and Chengxi Li}
\author{\texorpdfstring{\ProjectByline}{Yonghao Wang, Zebang Zhou, Yutao Wang, and Chengxi Li}}
\authornote{These authors contributed equally to this work.
\\
This project is supervised by Prof. Evangeline F. Y. Young.}
\affiliation{%
  \institution{The Chinese University of Hong Kong}
  \city{}
  \country{}
}
\renewcommand{\shortauthors}{Wang et al.}
\fi
\begin{abstract}
Large language models (LLMs) have demonstrated considerable potential
in automating complex engineering tasks through natural language
interaction and tool-assisted reasoning. However, applying LLM-based
agents to electronic design automation (EDA) remains challenging due
to the structural complexity of gate-level netlists, the need for
precise circuit manipulation, and the dependencies among multi-step
instructions. In this work, we present a tool-augmented LLM agent for
netlist question answering (QA), analysis, and transformation. The
proposed framework integrates intent-aware tool routing, adaptive
task planning, and structured evidence management to translate
natural language instructions into executable EDA operations.
By combining the reasoning capabilities of LLMs with deterministic
circuit analysis and synthesis tools, our framework supports
structural queries, formal verification, and logic optimization
while maintaining design consistency across interactions.
Experimental results on 67 test cases comprising 458 natural
language instructions demonstrate that our agent achieves prompt-level
success rates of 82.97\% and 93.67\% using GPT-4o-mini and Claude
Haiku 4.5, respectively, highlighting the potential of tool-augmented
LLM agents for automated netlist analysis and manipulation.
\end{abstract}
\keywords{Netlist, electronic design automation, tool calling, agent}

\maketitle

\section{Problem and Design Rationale}

\begin{figure}[t]
\centering
\includegraphics[width=\columnwidth]{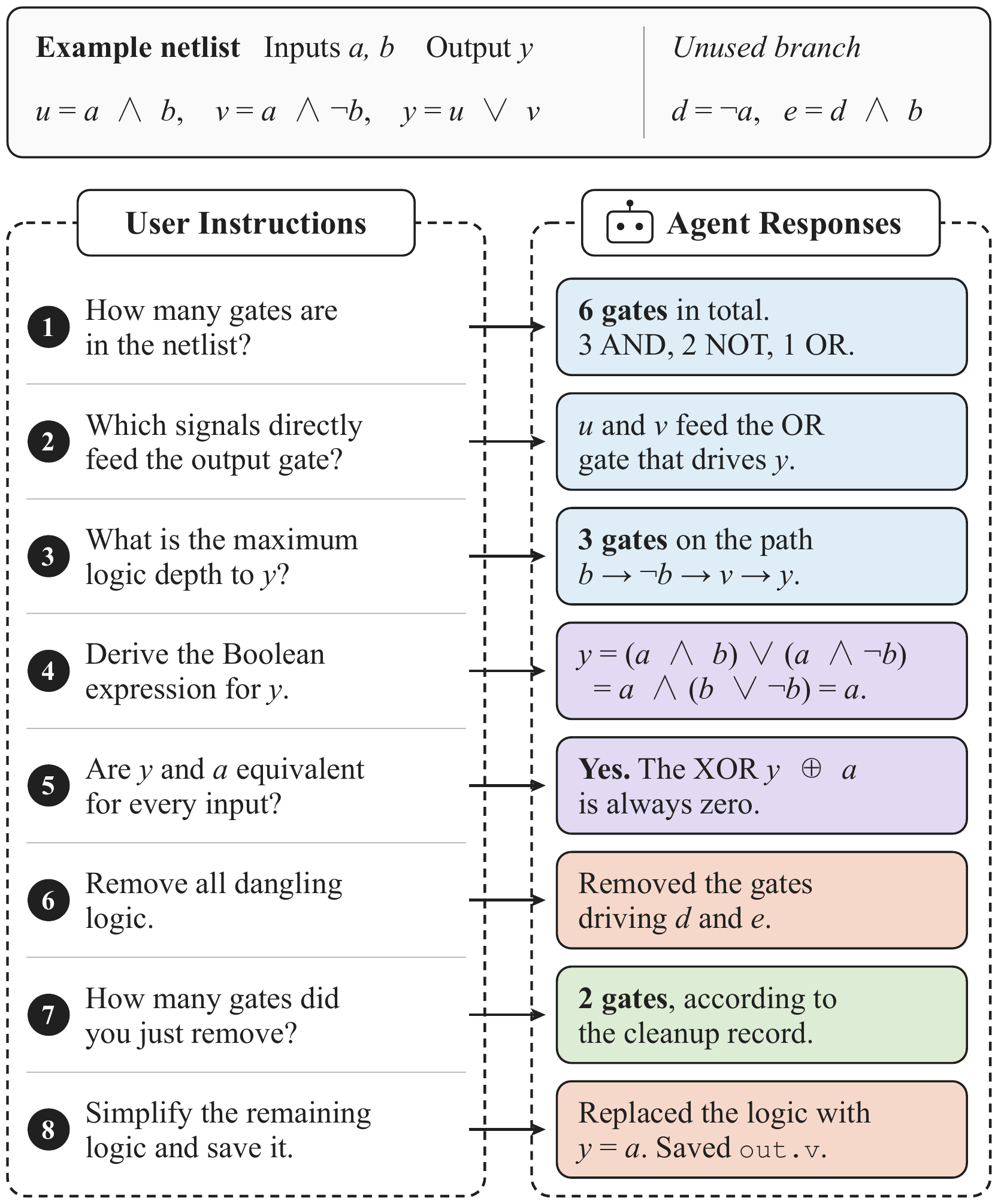}
\caption{An eight-turn netlist QA session. The agent analyzes a six-gate circuit, removes unused logic, and answers a follow-up using the cleanup record.}
\Description{Eight paired instructions and responses show structural analysis, Boolean reasoning, verification, cleanup, historical result reuse, and optimization.}
\label{fig:intro}
\end{figure}

The objective of this project is to develop an LLM-based agent
capable of answering natural language questions and performing
operations on gate-level Verilog netlists. Given a Verilog design
and a sequence of natural language instructions, the agent is
required to understand user intent, execute the corresponding
EDA operations, and return accurate responses. Supported tasks
include structural analysis, connectivity queries, Boolean
expression derivation, formal verification, logic optimization,
and netlist modification. Figure~\ref{fig:intro} illustrates an eight-turn session on a six-gate circuit.

\begin{figure*}[t]
    \centering
    \includegraphics[width=1\linewidth]{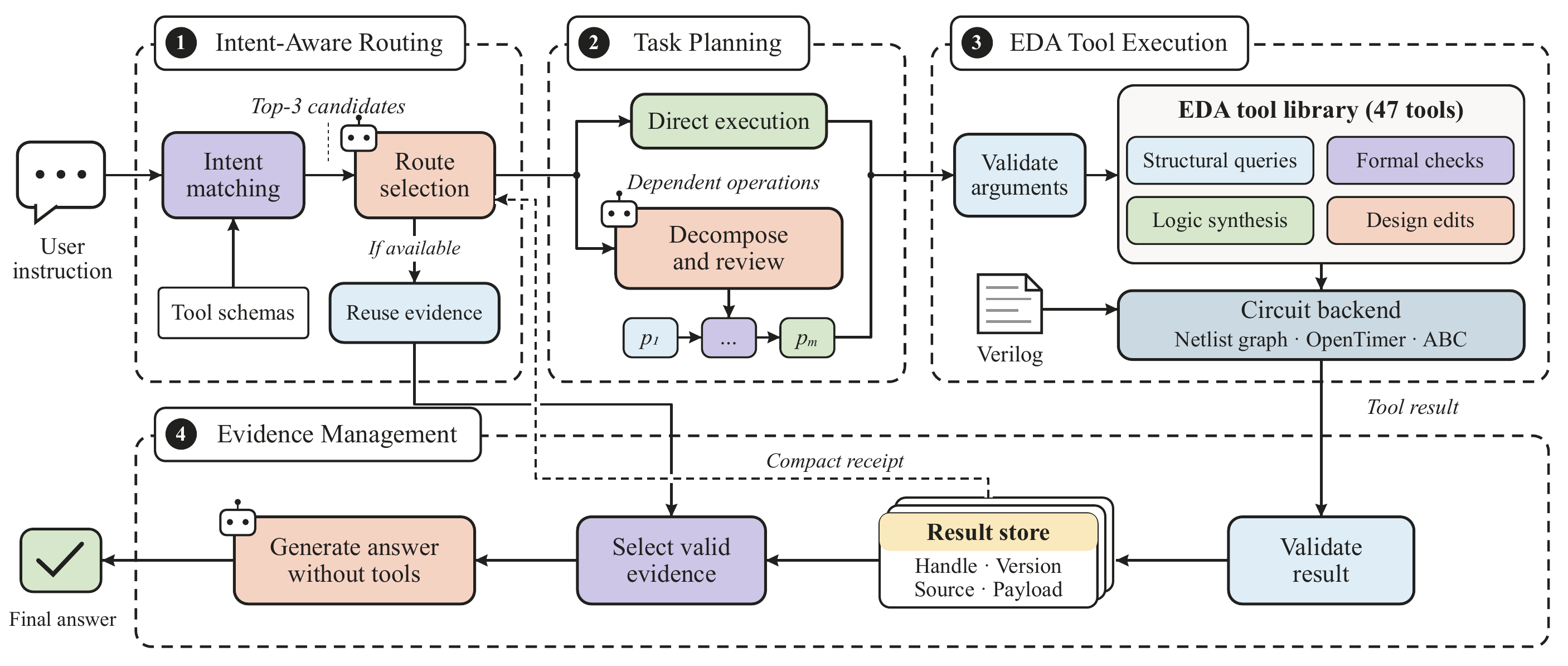}
    \caption{Overall architecture of the NetPilot. The framework integrates intent-aware routing, adaptive task planning, EDA tool execution, and structured evidence management to support multi-turn netlist interactions.}
    \Description{A controller chooses between direct execution, planning, and evidence reuse. Validated tool results feed back to the controller and support answer generation.}
    \label{fig:framework}
\end{figure*}

The design of the agent is motivated by three practical challenges.
First, directly processing large-scale Verilog netlists with LLMs
introduces substantial context overhead and may lead to inaccurate
circuit analysis. Second, complex instructions may require multiple
EDA operations, where the output of one operation serves as the
input to subsequent operations. Third, successive instructions
may depend on previous execution results or modifications to the
circuit, requiring consistent management of both the current design
state and historical information.

To address these challenges, we adopt a tool-augmented agent
architecture that separates natural language reasoning from
circuit-level execution. The LLM is responsible for instruction
understanding, tool selection, and task planning, while a
deterministic EDA backend performs the actual netlist analysis
and transformation. A centralized runtime manages tool execution,
intermediate results, and design states~\cite{src}, enabling the agent to
handle both independent queries and multi-step, context-dependent
tasks.

\phase{Task Formulation}
Given an initial gate-level Verilog netlist $G_0$ and a sequence
of natural language instructions
$\mathcal{Q}=(q_1,q_2,\ldots,q_T)$, the objective of the agent
is to generate an accurate response for each instruction while
maintaining the consistency of the underlying circuit design.
At each interaction step $t$, the agent takes the current netlist
$G_{t-1}$, the user instruction $q_t$, and the historical execution
records $\mathcal{H}_{t-1}$ as inputs:
\begin{equation}
    (r_t,G_t,\mathcal{H}_t)
    = \mathcal{A}(q_t,G_{t-1},\mathcal{H}_{t-1}),
    \label{eq:task}
\end{equation}
where $\mathcal{A}$ denotes the proposed agent, $r_t$ represents
the generated response, and $G_t$ denotes the resulting netlist
after processing the instruction.

The instructions can be broadly categorized into two types:
\textit{(1) Analysis and Query}, which retrieves structural or
functional information without modifying the circuit
($G_t=G_{t-1}$), and
\textit{(2) Transformation and Optimization}, which modifies
the netlist according to the specified requirements while
preserving its logical functionality
($G_t\equiv G_{t-1}$).
The execution history $\mathcal{H}_t$ stores intermediate results
and previous operations to support subsequent context-dependent
instructions.

\phase{Framework Overview}
Fig.~\ref{fig:framework} illustrates the overall architecture
of the proposed netlist QA agent. Given a natural language
instruction, the LLM controller identifies the user intent
and selects relevant execution routes through an intent-aware
routing mechanism. Depending on the operational dependencies,
the agent either directly invokes an appropriate EDA tool or
decomposes the instruction into multiple executable subtasks.

The selected operations are performed through a unified
library of 47 registered EDA tools, supported by a circuit
backend integrating structural netlist representations,
OpenTimer, and Berkeley ABC. The execution results are
validated and stored as structured evidence associated
with the corresponding design version.

During execution, compact result summaries are fed back
to the controller to guide subsequent decisions. For
context-dependent instructions, previously generated
evidence can be directly reused without redundant tool
invocations. Finally, the agent selects the relevant
evidence and generates a response to the user.

\begin{table*}[t]
\centering
\caption{Overview of the 47 registered EDA tools and their
supported functionalities.}
\label{tab:tools}
\small
\renewcommand{\arraystretch}{1.25}
\setlength{\tabcolsep}{0.014\textwidth}
\begin{tabular}{
@{}L{0.21\textwidth}
L{0.045\textwidth}
L{0.43\textwidth}
L{0.23\textwidth}@{}}
\toprule
\textbf{Category} &
\textbf{\#} &
\textbf{Registered Tools} &
\textbf{Functionality} \\
\midrule

Design Management
& 3
& \api{testcase_begin}, \api{load_design},
\api{write_design}
& Session initialization, netlist loading and export. \\

\midrule

Structural Queries
& 7
& \api{count_gates}, \api{find_gates},
\api{gate_info}, \api{list_ports},
\api{find_signals}, \api{signal_info},
\api{collection_op}
& Gate and signal inspection, structural statistics,
and collection operations. \\

\midrule

Connectivity Analysis
& 6
& \api{get_fanin_cone}, \api{get_fanout_cone},
\api{get_shared_fanin_cone},
\api{find_signals_with_fanout},
\api{find_signals_by_cone_size},
\api{get_buffer_tree_info}
& Fanin and fanout analysis, shared logic extraction,
and buffer tree inspection. \\

\midrule

Path and Depth Analysis
& 11
& \api{path_exists}, \api{enumerate_paths},
\api{find_paths_by_type}, \api{find_critical_paths},
\api{is_all_paths_through}, \api{is_on_critical_path},
\api{find_direct_pi_to_po_paths},
\api{find_articulation_points},
\api{is_pi_po_cut}, \api{max_depth},
\api{find_outputs_by_depth}
& Path identification, logic depth computation,
critical path analysis, and cut detection. \\

\midrule

Design Diagnostics
& 3
& \api{find_back_to_back_inverters},
\api{find_dangling_logic},
\api{find_floating_signals}
& Detection of redundant logic and structural
abnormalities. \\

\midrule

Sequential Circuit Analysis
& 3
& \api{get_clock_domain},
\api{list_ffs_by_clock},
\api{analyze_dff_d_logic}
& Clock domain identification and flip-flop
logic analysis. \\

\midrule

Boolean and Formal Analysis
& 5
& \api{derive_expr},
\api{check_signal_equivalence},
\api{check_input_symmetry},
\api{check_constant},
\api{find_signal_pairs_matching_target}
& Boolean expression derivation and formal
property checking. \\

\midrule

Logic Transformation and Optimization
& 8
& \api{rename}, \api{remap_gates},
\api{optimize_logic}, \api{insert_buffer},
\api{merge_equivalent_logic},
\api{propagate_constants},
\api{remove_dangling_logic},
\api{normalize_inverters}
& Logic restructuring, optimization, circuit
cleanup, and netlist modification. \\

\midrule

Design Equivalence Reporting
& 1
& \api{design_equivalent_check}
& Contest-defined design equivalence reporting. \\

\midrule
\textbf{Total} & \textbf{47} & & \\
\bottomrule
\end{tabular}
\end{table*}

\section{EDA Tool Library}

\subsection{Supported Tasks and Tool Categories}

To enable natural language interaction with gate-level
netlists, we develop a comprehensive EDA tool library
consisting of 47 registered tools covering circuit
analysis, functional reasoning, and netlist transformation.
Each tool encapsulates a specific EDA operation and
provides a standardized interface through which the
LLM agent can interact with the underlying circuit design.

As summarized in Table~\ref{tab:tools}, the tool library
supports a diverse range of tasks, from basic structural
queries to complex logic transformations. These tools
can be broadly organized into three functional groups.

\textbf{Circuit Analysis.}
This group provides fundamental capabilities for
understanding the structural and connectivity properties
of gate-level netlists. Supported operations include
gate counting, signal inspection, fanin and fanout cone
extraction, path enumeration, logic depth computation,
and sequential circuit analysis. These tools enable the
agent to retrieve circuit information at different
levels of granularity.

\textbf{Functional Reasoning.}
This group focuses on analyzing the Boolean functionality
of circuit components. It supports Boolean expression
derivation, constant detection, signal equivalence
checking, input symmetry analysis, and signal-pair
identification. Formal reasoning capabilities are
integrated through Berkeley ABC to provide deterministic
verification results for supported properties.

\textbf{Circuit Transformation and Optimization.}
This group enables the agent to modify the underlying
netlist according to user-specified requirements.
Supported operations include logic remapping, area
and depth optimization, buffer insertion, constant
propagation, equivalent logic merging, and dangling
logic removal. These operations can be applied to
either the complete design or specific circuit regions,
depending on the corresponding tool constraints.

In addition, the framework provides design management
tools for initializing sessions, loading Verilog
netlists, and exporting modified circuit designs,
thereby supporting an end-to-end netlist interaction
workflow.

\subsection{Unified Tool Interface}

To facilitate reliable interaction between the LLM and
heterogeneous EDA operations, all tools are registered
through a unified declarative interface. Each tool
specification defines its functionality, input parameters,
execution constraints, and backend implementation.
Domain tools additionally specify their expected
return structures.

Formally, a domain tool $\tau_i$ can be represented as
\begin{equation}
    \tau_i =
    (d_i,\mathcal{I}_i,\mathcal{O}_i,f_i),
\end{equation}
where $d_i$ denotes the functional description,
$\mathcal{I}_i$ and $\mathcal{O}_i$ represent the input
and output specifications, respectively, and $f_i$
denotes the corresponding backend implementation.

Given a selected tool $\tau_i$ and its validated
parameters $\theta_i$, the execution process can be
abstracted as
\begin{equation}
    (D_i,G')=f_i(G,\theta_i),
\end{equation}
where $G$ represents the current netlist, $D_i$ denotes
the execution result, and $G'$ represents the resulting
circuit state. For read-only operations, $G'=G$,
whereas transformation tools may modify the circuit
structure according to the specified requirements.

The unified interface allows the agent to interact with
different EDA functionalities through a consistent
tool-calling mechanism. It also facilitates tool
extension, parameter validation, and intermediate
result reuse across multiple execution steps.

\section{Tool Routing and Execution}

\subsection{Intent-Aware Tool Routing}

The proposed agent integrates a diverse set of EDA tools covering
structural analysis, connectivity queries, formal verification,
and netlist transformation. Exposing all available tools to the
LLM simultaneously increases the context overhead and introduces
ambiguity among tools with similar functionalities. To address
this issue, we employ an intent-aware routing mechanism that
dynamically selects a small subset of relevant tools for each
user instruction.

Given a natural language instruction $q_t$, the available tool
set $\mathcal{T}$, and the execution history
$\mathcal{H}_{t-1}$, the routing module evaluates candidate
actions based on semantic relevance and operational dependencies.
The top-$K$ candidate routes are selected as
\begin{equation}
\mathcal{C}_t =
\operatorname{TopK}_{a_i \in \mathcal{T}\cup\{a_{\mathrm{plan}}\}}
S(a_i,q_t,\mathcal{H}_{t-1}),
\end{equation}
where $S(\cdot)$ denotes the routing priority score,
$a_{\mathrm{plan}}$ represents the task planning action,
and $K$ is set to 3 in our implementation.

The agent supports three execution strategies according to
the instruction requirements:

\begin{itemize}
    \item \textbf{Direct Execution.}
    For instructions that can be completed by a single tool,
    the agent directly invokes the selected tool with the
    corresponding parameters, such as counting gates or
    querying signal connectivity.

    \item \textbf{Multi-Step Planning.}
    For instructions involving multiple dependent operations,
    the agent activates the planning module to decompose the
    instruction into a sequence of executable subtasks.
    For example, remapping specific gates within a fanin cone
    requires cone extraction, gate filtering, and logic
    transformation.

    \item \textbf{Historical Result Reuse.}
    When an instruction can be answered using previously
    obtained results, the agent retrieves the relevant
    execution records without invoking additional EDA tools.
\end{itemize}

The historical result reuse action is independently available
outside the top-$K$ candidate routes. This design allows the
agent to limit the number of exposed tools while retaining
the flexibility to handle both independent instructions and
context-dependent queries.

\subsection{Adaptive Task Planning and Validation}

Complex netlist instructions often involve multiple interdependent
operations that cannot be completed through a single tool invocation.
To handle such instructions, we introduce an adaptive task planning
mechanism that decomposes a user instruction into a sequence of
executable subtasks. Each subtask specifies an intermediate objective
whose execution results can be utilized by subsequent operations.

Given an instruction $q_t$ and the available execution history
$\mathcal{H}_{t-1}$, the planning module generates a task sequence
\begin{equation}
    \mathcal{P}_t =
    \mathcal{F}_{\mathrm{plan}}(q_t,\mathcal{H}_{t-1})
    = (p_1,p_2,\ldots,p_M),
\end{equation}
where $p_i$ denotes an individual subtask and $M$ represents the
number of subtasks. The generated plan undergoes a review process
before execution to identify missing operations and unresolved
dependencies. During execution, the agent monitors intermediate
results and can revise the plan when necessary.

To ensure reliable tool execution, we employ a two-stage validation
mechanism. \textit{Input validation} verifies the parameter types,
required arguments, and execution constraints before invoking an
EDA tool. \textit{Output validation} checks whether the returned
results conform to the predefined data types and structural
specifications. Validated results are subsequently stored and made
available for downstream operations, reducing the risk of invalid
tool invocations and inconsistent data propagation.

\section{Circuit Analysis and Transformation}

\subsection{Dependency-Aware Tool Execution}

Many netlist operations require identifying a specific region of
the circuit before performing further analysis or transformation.
To support such tasks, our framework enables intermediate results
to be directly referenced by subsequent tool invocations, forming
a data dependency chain across multiple EDA operations.

\begin{figure}[t]
    \centering
    \includegraphics[width=\linewidth]
    {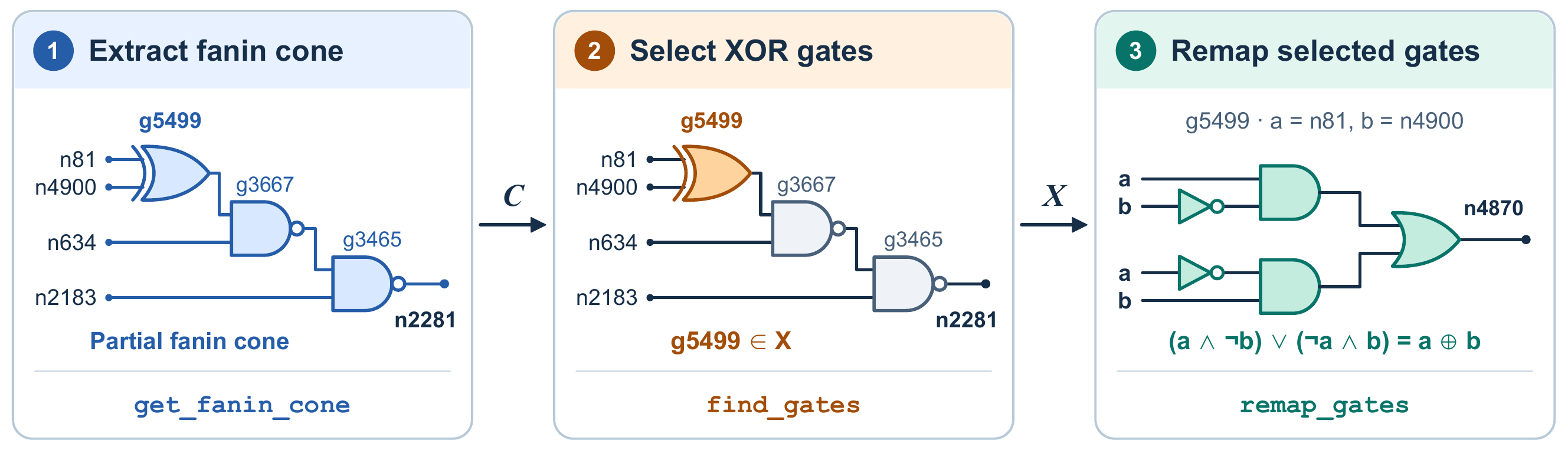}
    \caption{Illustration of dependency-aware tool execution
    for scoped logic remapping in Case 32. The agent first
    extracts the fanin cone of signal \texttt{n2281},
    identifies the target XOR gates, and subsequently
    remaps them using AND, OR, and NOT gates while
    preserving logical functionality. Here, $C$ and $X$
    denote the extracted fanin cone and the selected
    XOR gate collection, respectively.}
    \label{fig:cone}
\end{figure}

For example, consider the following instruction from Case 32~\cite{flows}.

\begin{quote}
\textit{Decompose all XOR gates in the fanin cone of n2281
into AND, OR, and NOT gates without changing functionality.}
\end{quote}

As illustrated in Fig.~\ref{fig:cone}, the agent decomposes this
instruction into three consecutive operations:
\textit{(1) Fanin Cone Extraction},
\textit{(2) Target Gate Identification}, and
\textit{(3) Logic Remapping}.

Specifically, given a netlist $G$ and a target signal $s$, the
agent first extracts its fanin cone:
\begin{equation}
    C = \mathcal{F}_{\mathrm{fanin}}(G,s).
\end{equation}
It then identifies all XOR gates within the extracted region:
\begin{equation}
    X = \{v \in V(C) \mid
    \operatorname{type}(v)=\mathrm{XOR}\},
\end{equation}
where $V(C)$ denotes the set of gates contained in $C$.
Finally, the selected gates are remapped using the specified
gate basis:
\begin{equation}
    G'=\mathcal{F}_{\mathrm{remap}}(G,X,\mathcal{B}),
\end{equation}
where $\mathcal{B}=\{\mathrm{AND},\mathrm{OR},\mathrm{NOT}\}$
denotes the target gate library. The transformation is required
to preserve the logical functionality of the original design,
such that $G'\equiv G$.

The same mechanism also supports multi-step structural queries.
For instance, identifying the common logic shared by two signals
$s_1$ and $s_2$ requires extracting their respective fanin cones
and computing the intersection of their gate sets:
\begin{equation}
    V_{\mathrm{shared}} =
    V(C_{s_1}) \cap V(C_{s_2}).
\end{equation}
By passing intermediate results through explicit references,
the framework enables precise control over the execution scope
while avoiding redundant circuit traversal and unnecessary
transmission of large gate collections to the LLM.

\subsection{Netlist State Synchronization}

To support both structural analysis and circuit transformation,
our framework maintains two complementary representations of
the circuit: a structural netlist graph $G$ for connectivity
queries and logic manipulation, and an OpenTimer-based circuit
representation $T$ for timing-related analysis. Since netlist
transformations may modify gates, signals, and their connections,
maintaining consistency between these two representations is
essential for reliable subsequent operations.

After each circuit transformation, the framework enforces the
following structural consistency constraint:
\begin{equation}
    \Pi(G_t)=\Pi(T_t),
\end{equation}
where $\Pi(\cdot)$ extracts the structural information of a
circuit, including gate instances, gate types, net identifiers,
and pin-to-net connections.

To maintain this consistency, the framework supports direct
synchronization and incremental updates. For incremental
synchronization, the structural changes introduced by a
transformation are first identified by comparing the netlist
before and after the operation:
\begin{equation}
    \Delta G_t =
    \operatorname{Diff}(G_{t-1},G_t).
\end{equation}
The corresponding changes are then applied to OpenTimer through
incremental Engineering Change Orders (ECOs):
\begin{equation}
    T_t=\operatorname{Update}(T_{t-1},\Delta G_t).
\end{equation}

The updated representations are subsequently checked for
structural consistency. If incremental synchronization fails,
the framework reconstructs the OpenTimer representation from
the updated netlist and validates it before replacing the
existing instance~\cite{sync}. This mechanism ensures that subsequent
EDA operations are performed on a consistent circuit state.

\subsection{Functional Equivalence Verification}

In addition to structural consistency, circuit transformations
must preserve the logical functionality of the original design.
Our framework integrates Berkeley ABC to support formal
reasoning and functional equivalence checking at the
combinational logic level.

Given two Boolean signals $u$ and $v$, their functional
equivalence can be formulated as
\begin{equation}
    u \equiv v
    \iff
    \forall \mathbf{x}\in\{0,1\}^{n},
    \quad u(\mathbf{x})=v(\mathbf{x}),
\end{equation}
where $\mathbf{x}$ represents the assignment of primary inputs
and flip-flop outputs. The equivalence checking problem can
be reduced to determining the satisfiability of an XOR-based
miter function:
\begin{equation}
    M(\mathbf{x}) =
    u(\mathbf{x})\oplus v(\mathbf{x}).
\end{equation}

If $M(\mathbf{x})$ is unsatisfiable, the two signals are
functionally equivalent. Otherwise, a satisfying assignment
provides a counterexample demonstrating their functional
difference. Accordingly, the verification module returns
one of three outcomes: \textit{Proven}, \textit{Disproven},
or \textit{Undecided}, depending on the verification result.

The verification capability supports both standalone
equivalence queries and the analysis of circuit functionality.
Its scope is restricted to combinational equivalence, with
flip-flop outputs treated as independent boundary variables.

\section{Structured Evidence Management}

\subsection{Structured Result Representation}

In multi-turn netlist interactions, intermediate execution
results often provide essential information for subsequent
instructions. However, certain EDA operations, such as fanin
cone extraction and path enumeration, may generate large
collections of gates and signals. Directly incorporating
these results into the LLM context introduces substantial
token overhead and increases the difficulty of managing
intermediate information.

To address this issue, we introduce a structured evidence
management mechanism that separates complete execution
results from their compact representations. Each successful
domain tool invocation generates a structured runtime
object, which can be represented as
\begin{equation}
    o_i = (h_i, a_i, \theta_i, D_i, e_i),
\end{equation}
where $h_i$ denotes a unique object identifier, $a_i$
represents the invoked tool, $\theta_i$ denotes the
corresponding parameters, $D_i$ contains the execution
results, and $e_i$ indicates the design version associated
with the operation.

Instead of transmitting the complete execution results to
the LLM, the framework generates a compact representation
containing the object identifier, execution status, result
type, and a concise summary. The complete results are
maintained by the runtime and can be accessed through
their corresponding identifiers.

For example, a fanin cone containing thousands of gates
can be represented by a single object identifier and its
gate count. Subsequent operations can directly reference
this object to perform gate filtering, structural analysis,
or logic transformation without explicitly transmitting
the entire gate collection to the LLM.

This mechanism reduces the context overhead associated
with large intermediate results while preserving the
information required for subsequent tool execution and
answer generation.

\begin{figure}[t]
    \centering
    \includegraphics[width=\linewidth]
    {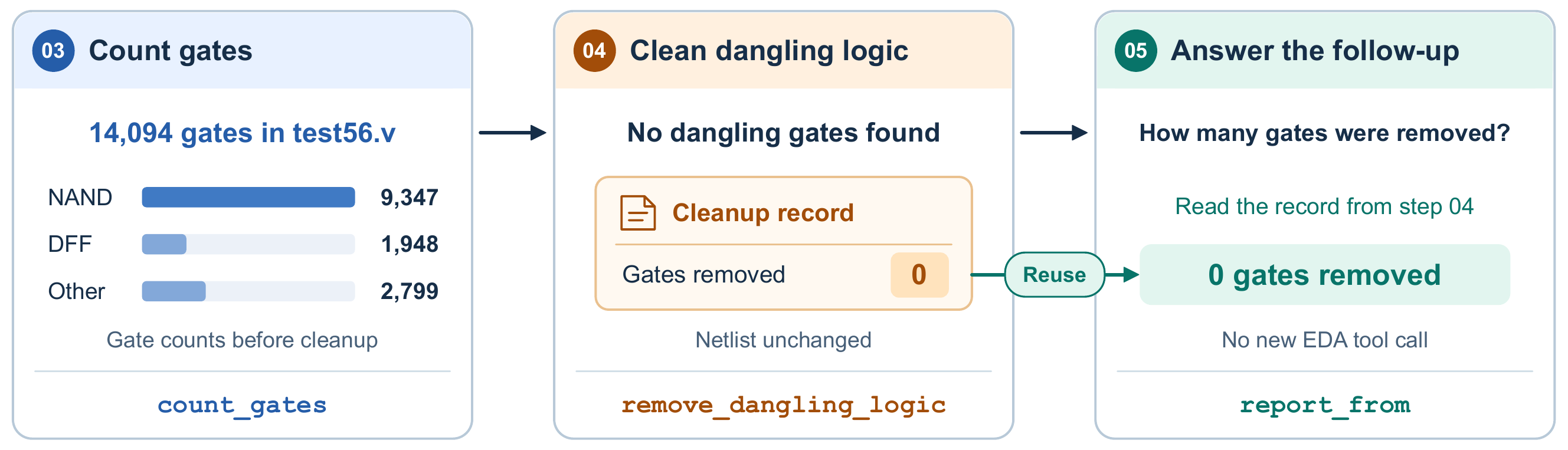}
    \caption{Illustration of historical evidence reuse in
    Case 56. The agent first performs gate counting and
    dangling logic removal. When a subsequent instruction
    requests the number of removed gates, the agent directly
    retrieves the stored transformation record without
    invoking additional EDA tools.}
    \label{fig:reuse}
\end{figure}

\subsection{Version-Aware Evidence Reuse}

Unlike conventional question answering tasks, netlist
interactions may involve successive modifications to the
underlying circuit. Consequently, previously generated
structural information may become outdated after a
circuit transformation. Directly reusing such information
can lead to incorrect analysis or unintended modifications
to the circuit.

To maintain consistency across interactions, the framework
associates each structural result with its corresponding
design version. Whenever a circuit modification is
committed, the design version is updated, and structural
objects associated with previous versions become invalid
for subsequent circuit operations.

Given the current design version $e_t$, the set of
version-compatible structural objects is defined as
\begin{equation}
    \mathcal{H}^{\mathrm{struct}}_t =
    \{o_i \in \mathcal{H}_t^{S}
    \mid e_i = e_t\},
\end{equation}
where $\mathcal{H}_t^{S}$ denotes the collection of stored
structural objects. Additional session and validity
constraints are applied before an object can be reused.

Historical transformation records, on the other hand,
can remain available for answering questions regarding
previous operations. These records preserve information
about the performed transformations, including the
affected gates and the number of modified or removed
instances when available.

As illustrated in Fig.~\ref{fig:reuse}, consider two
consecutive instructions that first request the removal
of dangling logic and subsequently ask how many gates
were removed. Repeating the cleanup operation would only
reflect the current circuit state and could therefore
produce an incorrect answer regarding the previous
operation. Instead, the agent retrieves the corresponding
transformation record and directly reports the stored
removal count.

By distinguishing structural information from historical
transformation records, the proposed mechanism supports
reliable multi-turn interactions, avoids redundant tool
invocations, and maintains consistency between historical
evidence and the evolving circuit design.

\section{Experimental Evaluation}

\subsection{Benchmark and Task Distribution}

To evaluate the effectiveness of the proposed agent, we conduct
experiments on a benchmark consisting of 67 test cases and
458 natural language instructions~\cite{flows}. Each test case
contains a gate-level Verilog netlist and a sequence of
instructions covering structural analysis, connectivity queries,
functional verification, logic transformation, and design
optimization.

Unlike independent question answering tasks, the instructions
within each test case share a common circuit state. An instruction
may depend on intermediate results generated by previous
operations or modifications made to the underlying netlist.
Consequently, the benchmark evaluates both the agent's ability
to execute individual instructions and its capability to manage
multi-step, context-dependent interactions.

To characterize the computational requirements of the benchmark,
we categorize the instructions according to the number of tool
invocations specified in their reference execution flows.
As summarized in Table~\ref{tab:shape}, the benchmark contains
four types of execution patterns, ranging from historical
result reuse to multi-step tool execution.

\begin{table}[t]
\centering
\caption{Distribution of benchmark instructions according to
the number of required tool invocations in the reference flows.}
\label{tab:shape}
\small
\renewcommand{\arraystretch}{1.2}
\begin{tabular*}{\linewidth}
{@{\extracolsep{\fill}}lrrr@{}}
\toprule
\textbf{Execution Pattern} &
\textbf{Number} &
\textbf{Ratio} &
\textbf{Calls} \\
\midrule
Historical Result Reuse & 13 & 2.84\% & 0 \\
Single-Tool Execution & 422 & 92.14\% & 422 \\
Two-Tool Execution & 18 & 3.93\% & 36 \\
Three-Tool Execution & 5 & 1.09\% & 15 \\
\midrule
\textbf{Total} & \textbf{458} &
\textbf{100.00\%} & \textbf{473} \\
\bottomrule
\end{tabular*}
\end{table}

Among the 458 instructions, 422 (92.14\%) can be completed
through a single tool invocation in the reference flows,
including design management operations. The remaining
36 instructions require either multiple tool invocations
or historical result reuse. Specifically, 23 instructions
involve multiple interdependent operations, while
13 instructions can be answered directly using previously
generated execution results.

Overall, the reference flows contain 473 tool invocations,
corresponding to an average of 1.033 calls per instruction.
This distribution motivates the integration of direct tool
execution, adaptive task planning, and structured evidence
management within a unified agent framework.

\subsection{Experimental Setup and Evaluation Metrics}

\textbf{Experimental Setup.}
We evaluate the proposed framework using two lightweight
large language models, GPT-4o-mini and Claude Haiku 4.5,
to investigate its performance under different reasoning
and tool-calling capabilities. Both models are evaluated
on the same benchmark using a common EDA backend and
validation framework.

The experiments employ intent-based tool matching,
flat parameter schemas, automatic tool visibility,
and isolated answer-generation contexts. The residual
planner is disabled in the evaluated configuration.
Each instruction is subject to a maximum execution
time of 300 seconds. The evaluation is conducted in
fast mode, in which independent equivalence checking
of circuit transformations is disabled~\cite{runs}.

\textbf{Evaluation Metrics.}
We evaluate the agent from two complementary perspectives:
instruction-level execution accuracy and case-level task
completion. In addition, we measure the computational
resources consumed during agent execution.

The \textit{Prompt Success Rate (PSR)} measures the
proportion of natural language instructions that satisfy
their corresponding validation criteria:
\begin{equation}
    \mathrm{PSR} =
    \frac{N_{\mathrm{prompt}}^{\mathrm{pass}}}
    {N_{\mathrm{prompt}}^{\mathrm{total}}}
    \times 100\%,
    \label{eq:psr}
\end{equation}
where $N_{\mathrm{prompt}}^{\mathrm{pass}}$ and
$N_{\mathrm{prompt}}^{\mathrm{total}}$ denote the number
of successfully completed instructions and the total
number of instructions, respectively.

The \textit{Case Success Rate (CSR)} measures the proportion
of test cases in which all evaluated instructions are
successfully completed:
\begin{equation}
    \mathrm{CSR} =
    \frac{N_{\mathrm{case}}^{\mathrm{pass}}}
    {N_{\mathrm{case}}^{\mathrm{total}}}
    \times 100\%,
    \label{eq:csr}
\end{equation}
where $N_{\mathrm{case}}^{\mathrm{pass}}$ represents the
number of fully successful test cases and
$N_{\mathrm{case}}^{\mathrm{total}}$ represents the total
number of test cases.

PSR reflects the agent's ability to understand and execute
individual instructions, while CSR provides a stricter
assessment of its reliability throughout a complete
multi-turn netlist interaction.

To evaluate execution efficiency, we additionally report
the total number of LLM requests, token consumption,
and elapsed execution time. Instructions affected by
timeouts, validation exceptions, or incomplete execution
are retained in the evaluation denominator.

\subsection{Quantitative Results}

\textbf{Overall Performance.}
Table~\ref{tab:models} summarizes the experimental results
of the proposed framework with the two LLM backbones.
The agent achieves competitive instruction-level
performance across both models, successfully completing
more than 80\% of the benchmark instructions.

\begin{table}[t]
\centering
\caption{Overall performance and execution efficiency of
the proposed agent using different LLM backbones.
The best result for each metric is highlighted in bold.}
\label{tab:models}
\small
\renewcommand{\arraystretch}{1.2}
\begin{tabular*}{\linewidth}
{@{\extracolsep{\fill}}lrr@{}}
\toprule
\textbf{Metric} &
\textbf{GPT-4o-mini} &
\textbf{Claude Haiku 4.5} \\
\midrule
\multicolumn{3}{l}{\textit{Task Completion}} \\
\midrule
Successful Prompts & 380/458 & \textbf{429/458} \\
PSR (\%) $\uparrow$ & 82.97 & \textbf{93.67} \\
Successful Cases & 29/67 & \textbf{53/67} \\
CSR (\%) $\uparrow$ & 43.28 & \textbf{79.10} \\
\midrule
\multicolumn{3}{l}{\textit{Execution Efficiency}} \\
\midrule
LLM Requests $\downarrow$ &
1,052 & \textbf{945} \\
Total Tokens $\downarrow$ &
\textbf{5,623,667} & 6,424,843 \\
Execution Time (s) $\downarrow$ &
4,890.84 & \textbf{4,123.60} \\
\bottomrule
\end{tabular*}
\end{table}

Specifically, the GPT-4o-mini-based agent successfully
completes 380 out of 458 instructions, achieving a PSR
of 82.97\%. With Claude Haiku 4.5 as the backbone,
the number of successfully completed instructions
increases to 429, corresponding to a PSR of 93.67\%.
This represents an improvement of 10.70 percentage points
in instruction-level success rate.

A more substantial difference is observed in case-level
performance. The GPT-4o-mini-based agent successfully
completes 29 out of 67 test cases, achieving a CSR of
43.28\%, whereas the Claude Haiku 4.5-based agent
completes 53 test cases, achieving a CSR of 79.10\%.
The resulting improvement of 35.82 percentage points
highlights the importance of reliable tool invocation
and consistent execution throughout multi-turn
interactions.

Since a test case may contain multiple interdependent
instructions, an incorrect intermediate operation can
affect subsequent tasks. Even an isolated instruction
failure prevents the corresponding case from being
counted as fully successful. This explains why case-level
success rates are more sensitive to individual execution
errors than prompt-level success rates.

\textbf{Instruction-Level Comparison.}
To further investigate the performance differences
between the two LLM backbones, we conduct a paired
comparison of their execution outcomes on the same
458 instructions.

\begin{table}[t]
\centering
\caption{Paired instruction-level execution outcomes of
GPT-4o-mini and Claude Haiku 4.5 on the same benchmark.}
\label{tab:pair}
\small
\renewcommand{\arraystretch}{1.2}
\begin{tabular*}{\linewidth}
{@{\extracolsep{\fill}}lrrr@{}}
\toprule
& \multicolumn{2}{c}{\textbf{Claude Haiku 4.5}} & \\
\cmidrule(lr){2-3}
\textbf{GPT-4o-mini} &
\textbf{Pass} &
\textbf{Fail} &
\textbf{Total} \\
\midrule
Pass & 379 & 1 & 380 \\
Fail & 50 & 28 & 78 \\
\midrule
\textbf{Total} &
\textbf{429} &
\textbf{29} &
\textbf{458} \\
\bottomrule
\end{tabular*}
\end{table}

As shown in Table~\ref{tab:pair}, both models successfully
complete 379 instructions and fail on 28 instructions,
yielding consistent execution outcomes on 407 out of
458 instructions (88.86\%). Among the remaining
51 instructions, Claude Haiku 4.5 successfully handles
50 instructions that GPT-4o-mini fails to complete,
while GPT-4o-mini succeeds on one instruction that
Claude Haiku 4.5 fails to complete.

These results indicate that the two backbones share
a substantial set of successfully executed tasks.
The performance difference is primarily associated
with instructions that exhibit different execution
outcomes under the two models, motivating further
investigation into their tool-calling behavior.

\textbf{Execution Efficiency.}
In terms of computational efficiency, the GPT-4o-mini-based
agent requires 1,052 LLM requests and consumes approximately
5.62 million tokens, with a total execution time of
4,890.84 seconds. In comparison, the Claude Haiku 4.5-based
agent requires 945 LLM requests and consumes approximately
6.42 million tokens, completing the benchmark in
4,123.60 seconds.

Compared with GPT-4o-mini, Claude Haiku 4.5 reduces the
number of LLM requests by 10.17\% and the overall execution
time by 15.69\%, while increasing token consumption by
14.25\%. The average number of tokens per request is
approximately 5,346 for GPT-4o-mini and 6,799 for
Claude Haiku 4.5.

These observations reveal a trade-off between interaction
frequency and token consumption. Although Claude Haiku 4.5
processes more tokens per request, it completes the
benchmark with fewer model interactions and a shorter
overall execution time.

\subsection{Error Analysis}

To identify the limitations of the proposed framework,
we examine unsuccessful instructions and intermediate
execution logs. The observed failures can be associated
with tool parameter generation, execution evidence
selection, and benchmark validation.

\textbf{Tool Parameter Errors.}
Accurate parameter generation is essential for reliable
interaction between LLMs and EDA tools. Certain operations,
such as logic remapping, constant propagation, and buffer
insertion, support multiple execution modes with different
parameter constraints. Incorrect parameter combinations
may result in rejected tool invocations and additional
reasoning iterations.

The GPT-4o-mini-based agent produces 298 tool-error
events across 42 instructions, whereas the Claude
Haiku 4.5-based agent produces only one tool-error
event, caused by a missing gate argument in Case 76.
The substantial difference suggests that the ability
of the underlying LLM to comply with tool specifications
is an important factor in overall execution reliability.

It should be noted that multiple tool-error events may
occur within a single instruction because the agent
can attempt to correct invalid arguments and retry
the operation. Therefore, the number of tool-error
events does not directly correspond to the number
of unsuccessful instructions.

\textbf{Incorrect Evidence Selection.}
In multi-step interactions, successful tool execution
does not necessarily guarantee a correct final response.
The agent must also identify the execution result that
directly corresponds to the user's request.

For example, in Case 56, the GPT-4o-mini-based agent
successfully performs both dangling logic detection
and removal. However, it selects the detection result
instead of the transformation record when generating
the final response. Although both results indicate
zero dangling gates, the selected evidence fails to
establish that the requested removal operation has
been performed.

This example highlights the importance of maintaining
explicit associations between user instructions,
tool invocations, and their corresponding execution
results. It also motivates the use of structured
evidence management and terminal transformation
records to support reliable answer generation.

\textbf{Validation Limitations.}
Both models encounter identical validation exceptions
on ten instructions, including three path existence
queries and seven logic-depth queries. These exceptions
are retained as unsuccessful outcomes in the reported
results.

Consequently, the reported success rates reflect the
end-to-end performance of the agent, EDA backend,
and validation framework. They should be interpreted
within the evaluated configuration, particularly
because independent transformation equivalence checking
is disabled in fast mode.

Overall, the experimental results demonstrate the
feasibility of employing lightweight LLMs for
natural language-driven netlist analysis and
transformation. Further improvements in parameter
constraint handling, evidence selection, and validation
robustness may enhance the reliability of complex
multi-turn EDA workflows.

\section{Conclusion}
The project treats a circuit operation and its use as evidence as distinct decisions. Explicit handles constrain the scope of a rewrite, and version checks prevent a later edit from using an obsolete collection. The same mechanism lets a follow-up question refer to a completed mutation. A controlled evaluation of the current router should report these two workloads separately, alongside single-call prompts, to reveal whether improvements come from planning or from better use of stored results.

\begingroup
\raggedright

\endgroup
\end{document}